\documentclass[letterpaper, 10 pt, conference]{ieeeconf}

\IEEEoverridecommandlockouts

\usepackage{graphicx}
\usepackage{amsmath,amssymb}
\usepackage{booktabs}
\usepackage[backend=biber,style=ieee,sorting=none]{biblatex}
\AtBeginBibliography{\small}

\title{\LARGE \bf
AnchorGen: Consistent 3D Vehicle Asset Generation from Sparse Roadside Observations
}

\author{%
\authorblockN{Yunong Mao$^{1,2,4}$, Yichen Zhang$^{1,2}$, Ruixue Zong$^{1,2}$, Miaoxin Shen$^{1,2,3}$, and Lei He$^{1,2,*}$}
\authorblockA{$^{1}$School of Vehicle and Mobility, Tsinghua University, Beijing 100084, China\\
$^{2}$State Key Laboratory of Intelligent Green Vehicle and Mobility, Tsinghua University, Beijing 100084, China\\
$^{3}$University of Chinese Academy of Sciences, Beijing, China\quad
$^{4}$Inner Mongolia University, Hohhot, China\\
$^{*}$Corresponding author: Lei He (helei2023@tsinghua.edu.cn)}
}

\begin{document}

\maketitle
\thispagestyle{empty}
\pagestyle{empty}

\begin{abstract}
Large, diverse libraries of realistic 3D vehicle assets support traffic scene reconstruction and autonomous driving simulation.
Acquiring dense multi-view scans of individual vehicles is costly and time-consuming.
Routine traffic recordings from fixed roadside cameras at urban intersections provide images of diverse vehicles for reuse in asset generation.
However, limited view coverage, low resolution, and occlusion can lead to conflicting predictions of the same vehicle's geometry and appearance across views.
To address this issue, we propose AnchorGen, a training-free framework for 3D vehicle asset generation from roadside traffic observations.
Anchor-Guided Structure Consensus (ASC) uses cross-view agreement to fill gaps and remove spurious geometry.
On the refined structure, Spatially Adaptive Velocity Fusion (SVF) suppresses conflicting local predictions while preserving complementary geometry and appearance cues.
AnchorGen achieved the lowest Chamfer distance and highest F-scores on the Roadside dataset and improved novel-view rendering on Toys4K and GSO.
By transforming routine roadside observations into reusable vehicle assets, our method can broaden the range of realistic traffic scenarios available for autonomous driving simulation and evaluation.
\end{abstract}

\section{INTRODUCTION}

Traffic simulators use libraries of 3D vehicle assets to recreate real-world road scenes for the controlled evaluation of autonomous driving systems.
These simulators~\cite{Xu2025CRUISE,Yang2023UniSim} can place or replace vehicle assets and vary their positions, orientations, and trajectories to synthesize sensor observations for new traffic interactions.
In multi-view rendering, vehicle geometry determines how silhouettes and occlusion patterns vary with viewpoint, while surface textures encode vehicle-specific details such as paint color and markings.
Building such libraries at scale requires an efficient way to acquire faithful 3D representations of real vehicles.

Vehicle manufacturers develop detailed 3D models as part of the vehicle design process.
Restrictions on sharing these proprietary models can create data silos across manufacturers, making it difficult to build asset libraries that span multiple brands.
Dedicated multi-view capture enables the construction of high-quality vehicle assets without access to proprietary vehicle models.
For example, 3DRealCar~\cite{Du2025ThreeDRealCar} collects an average of about 200 RGB-D images from viewpoints around each stationary vehicle.
Such per-vehicle capture requires dedicated personnel, equipment, and time, with the overall cost increasing as the asset library expands.
Fixed roadside cameras~\cite{sochor2018boxcars,zimmer2023tumtraf} routinely capture passing vehicles on urban roads and at intersections.
Over time, these recordings document a wide range of vehicle makes, body styles, sizes, colors, and exterior conditions and may include rare models that are difficult to source for dedicated scans.
Generating standalone, reusable 3D assets from these observations could lower the cost of expanding vehicle asset libraries by reducing reliance on proprietary models and dedicated scans of individual vehicles.

At the heights and distances typical of roadside cameras, however, vehicles often occupy few pixels, making body contours, window boundaries, and small parts difficult to distinguish.
Camera placement and vehicle trajectories limit the range of available viewpoints, while occlusion by other road users, shadows, specular reflections, and glare can further obscure surface details.
Generative image enhancement can make these details more visible but may introduce geometric inconsistencies across views.
Image-conditioned 3D generators~\cite{Liu2023Zero1to3ZO,Long2023Wonder3DSI,Xu2024InstantMeshE3,Zhao2025Hunyuan3D2S} use learned priors to infer the geometry and appearance of unseen surfaces, while multi-view conditioning~\cite{Kani2023UpFusionNV,Xiang2024Structured3L} reduces single-view ambiguity by combining complementary observations.
Differences in visibility and image quality, together with inconsistencies introduced during enhancement, can still lead to conflicting predictions of the same vehicle's overall shape and local details.
Directly aggregating these predictions can yield holes, distorted parts, or overlapping geometry.
In two-stage generation~\cite{Xiang2024Structured3L}, the coarse structure determines where local features are generated, making structural omissions difficult to recover during the detail stage.
The challenge is therefore to preserve complementary cues across roadside views while resolving conflicts in both global structure and local detail.

To address this challenge, we propose AnchorGen, a framework for generating standalone 3D vehicle assets from sparse roadside images.
Our key idea is to use cross-view agreement first to refine the overall vehicle shape and then to guide the fusion of local predictions.
Anchor-Guided Structure Consensus (ASC) uses the coarse structure generated from an anchor view as a common reference for the remaining views.
It fills gaps and removes spurious geometry only when multiple views support the change.
Even after structural refinement, views can disagree on local details, and the reliability of each view can vary across regions.
During structured latent (SLAT) sampling, Spatially Adaptive Velocity Fusion (SVF) therefore adjusts the weight of each input view according to local agreement, suppressing conflicting predictions while preserving complementary geometry and appearance cues.

We evaluate geometric accuracy on real roadside vehicles and assess generalization to other object categories through novel-view rendering on Toys4K~\cite{Stojanov2021UsingST} and GSO~\cite{Downs2022GoogleSO}.
Our main contributions are as follows:
\begin{itemize}
\item We introduce AnchorGen, a framework for generating 3D vehicle assets from sparse roadside observations. It resolves conflicting predictions across views while preserving complementary information about vehicle geometry and appearance.
\item We demonstrate the reusability of the generated vehicle assets in reconstructed traffic scenes, enabling the synthesis of diverse traffic configurations beyond those captured in the original recordings and supporting the generation of richer training data for autonomous driving.
\item Extensive experiments and visual comparisons show that our method generates more accurate and coherent geometry for roadside vehicles and generalizes well to other object categories, as demonstrated by improved novel-view rendering on Toys4K and GSO.
\end{itemize}

\section{RELATED WORK}

\subsection{Vehicle Data Acquisition}

Data acquisition for 3D vehicle modeling often involves a trade-off between data quality and acquisition cost.
For example, Du et al.~\cite{Du2025ThreeDRealCar} collected dense RGB-D images by circling each stationary vehicle at different camera heights.
This approach provides extensive surface coverage, but the need to scan each vehicle individually limits its scalability.
Rare vehicle models are especially difficult to locate for dedicated scans.
Onboard images from routine driving support 3D vehicle modeling~\cite{Cao2026AssetHarvester,Du2025DreamCar} and view synthesis across camera configurations~\cite{zhang2026gs}.
However, the relative motion between the camera and surrounding vehicles often restricts the available viewpoints, even over extended sequences.

Roadside observations~\cite{sochor2018boxcars,zimmer2023tumtraf} can be used to synthesize onboard surround-view videos and LiDAR scans~\cite{huang2026r2v}.
In recordings from a single fixed camera~\cite{Liang2025RoadsideSplat}, successive frames reveal different parts of a passing vehicle, but the range of viewpoints depends on its trajectory.
In this work, we exploit complementary observations from roadside cameras deployed at different approaches to an intersection.
This acquisition strategy broadens viewpoint coverage while reducing the labor and equipment required for dedicated vehicle scans.
Continued monitoring also allows observations of rare vehicle models to accumulate over time without targeted data collection.

\subsection{3D Vehicle Asset Construction}

Scene reconstruction methods~\cite{Yang2023UniSim,Xu2025CRUISE,Li2026DecoupleGS} model moving vehicles separately from the static background and align observations along each vehicle's trajectory in a vehicle-centered coordinate frame.
Overlapping views help constrain the geometry of visible surfaces, but vehicle parts that remain occluded throughout the recording are difficult to reconstruct.
Reusing a vehicle asset in a new scene~\cite{chen2021geosim,Du2025RoCoSim} often requires rendering it from viewpoints well outside the range of the original observations.
From these viewpoints, even models that closely reproduce the recorded images may exhibit gaps in the bodywork or other artifacts~\cite{Ljungbergh2026R3D2,Yang2025GenAssets}.

Generative approaches address this limitation by inferring the geometry and appearance of unobserved surfaces.
Some approaches~\cite{liu2024vqa,xiao20263dcargen} synthesize images from additional viewpoints to guide 3D reconstruction.
Others~\cite{Du2025DreamCar,Yang2025GenAssets} incorporate vehicle-specific diffusion priors into reconstruction or learn a generative model of 3D assets from camera and LiDAR recordings.
Several plausible vehicle shapes can nevertheless fit the same partial observations.
Multimodal methods~\cite{Xiao2026MMTRELLISPG} reduce this ambiguity by using LiDAR measurements of the target vehicle to guide voxel occupancy during denoising.
We instead exploit complementary roadside RGB observations to constrain vehicle geometry and appearance while completing unobserved surfaces.

\begin{figure*}[t]
	\centering
	\includegraphics[width=0.95\linewidth]{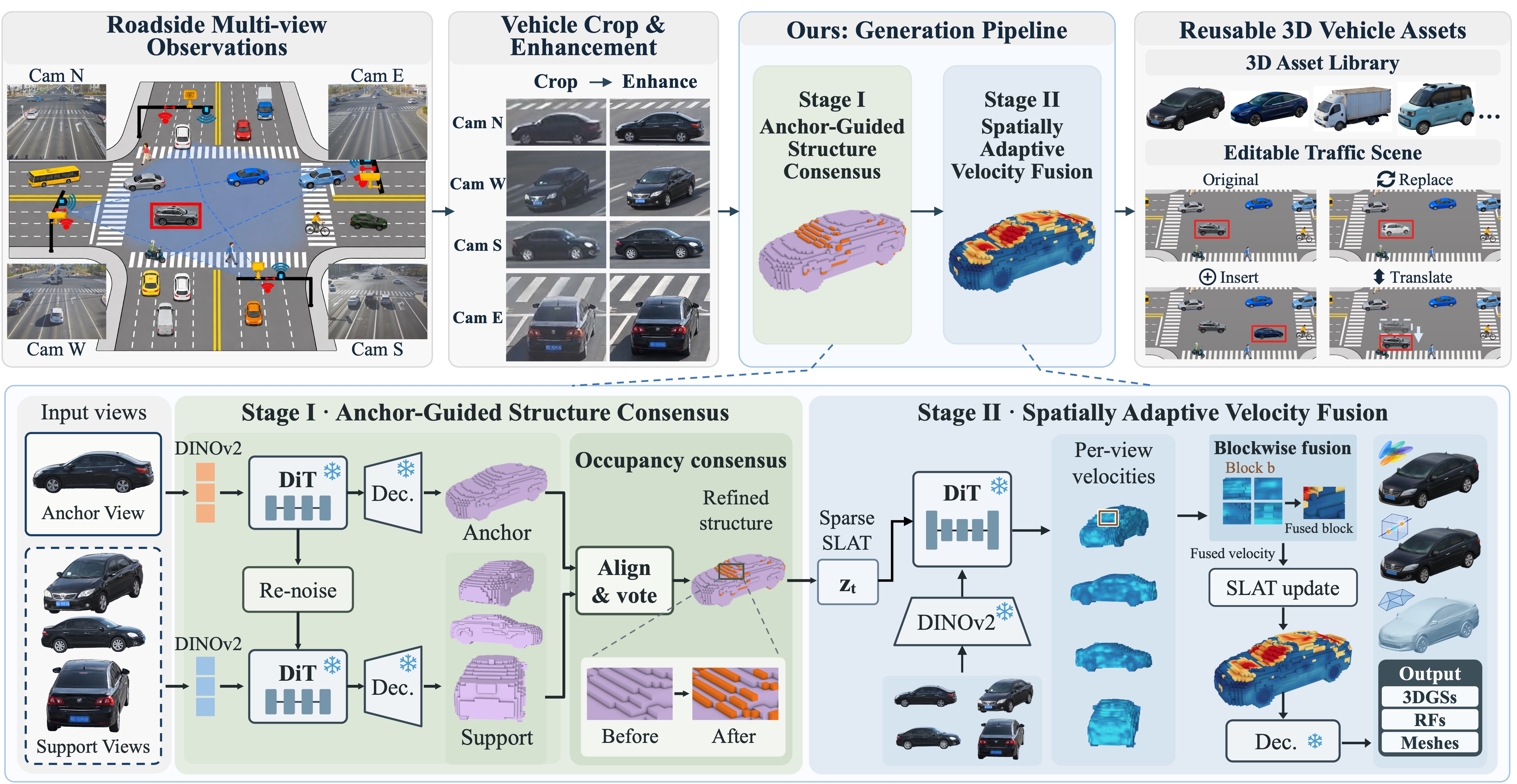}
	\caption{\textbf{Overview of AnchorGen for 3D vehicle asset generation and reuse.}
The top row illustrates the complete workflow, from multi-view roadside observations and vehicle image enhancement to 3D asset generation and traffic scene editing.
The bottom row details the two-stage generation process.
ASC refines the anchor structure through cross-view occupancy consensus.
SVF subsequently integrates complementary local predictions on the refined structure while suppressing cross-view conflicts.
}
 \label{method}
\end{figure*}

\subsection{Multi-View Fusion in 3D Generation}

Multi-view generation methods~\cite{Kani2023UpFusionNV,Chang2025ReconViaGenTA} encode relationships across input images to extract features that guide novel-view synthesis or 3D generation.
The original multi-image inference scheme for structured 3D latents~\cite{Xiang2024Structured3L} leaves the relative reliability of individual views at each location implicit.
Recent routing methods~\cite{Sun2026ROAR3DRA,Qu2026UMI3DR3} estimate the affinity between each 3D token or voxel and the input images to select the most relevant view.
Adaptive fusion~\cite{li2026mv} retains contributions from multiple views and uses cross-attention entropy to weight their predictions during both sparse structure and structured latent generation.
In the latter stage, geometric visibility provides an additional cue for weighting views according to which surfaces they observe.

Although visibility and attention cues help identify informative views, they do not directly measure agreement among view-conditioned predictions.
Even clear views of the same vehicle part can lead to conflicting estimates of its geometry and appearance.
We therefore use cross-view agreement to guide structural refinement and the subsequent fusion of local flow velocity predictions.

\section{METHOD}

In this paper, we present a pipeline for generating reusable 3D vehicle assets from sparse roadside observations, as illustrated in Fig.~\ref{method}.
We first segment and crop the same vehicle from images captured by different roadside cameras at an intersection.
Each vehicle crop is enhanced using the remaining views as references to improve the visibility of fine details while encouraging cross-view consistency.
Given these enhanced RGB observations, AnchorGen performs 3D generation in two stages.
ASC (Sec.~\ref{sec:anchor-structure}) establishes a coherent vehicle structure through cross-view occupancy consensus.
On the refined structure, SVF (Sec.~\ref{sec:slat-fusion}) adaptively integrates local predictions from all views to recover vehicle geometry and appearance.
The resulting 3D assets can be collected into a reusable asset library and subsequently employed to replace, insert, and translate vehicles in reconstructed traffic scenes.

\subsection{Anchor-Guided Structure Consensus (ASC)}
\label{sec:anchor-structure}

To reconcile conflicting shape predictions across sparse roadside views, we introduce Anchor-Guided Structure Consensus (ASC), which establishes a common structural reference for multi-view refinement.
For each input view, we generate a coarse occupancy mask and compute its mean intersection over union (IoU) with the other masks after pairwise alignment.
We select the highest-scoring view as the anchor and designate the remaining views as support views for structural refinement.

Each support view refines the same anchor structure with complementary shape cues, limiting discrepancies that can arise when shapes are generated independently.
We update the reference structure only where multiple support views agree on the addition or removal of geometry.

\noindent\textbf{Anchor-conditioned continuation.}
To preserve the overall shape of the anchor while allowing each support view to introduce complementary structural information, we resume denoising from a shared intermediate state derived from the anchor latent.
We reuse the sparse-structure latent $z_a$ and occupancy mask $M_a$ of the selected anchor view $I_a$.
We re-noise $z_a$ to timestep $t_r$ using the original noise $\epsilon_a$ and the forward noising schedule.
The resulting shared state is
\begin{equation}
z_r = (1-t_r)z_a +
\bigl[\sigma_{\min} + (1-\sigma_{\min})t_r\bigr]\epsilon_a,
\label{eq:anchor_renoising}
\end{equation}
where $\sigma_{\min}$ is the sampler's minimum noise scale.
The restart timestep $t_r$ controls the trade-off between retaining the anchor shape and allowing the support views to revise it.
A larger $t_r$ reduces the contribution of $z_a$ and leaves more denoising steps for each support view.
At $t_r$, all support branches start from the same state $z_r$, which retains information about the initial shape.
Each branch follows the same remaining timestep schedule under its own image condition, which can supply shape cues missing from the anchor view.
The subsequent occupancy vote therefore compares view-conditioned revisions of a common coarse shape.

\noindent\textbf{Occupancy alignment and consensus.}
To distinguish consistent structural corrections from discrepancies caused by orientation differences, we align the occupancy predictions of all support views with the anchor structure before consensus voting.
Without camera poses, the binary masks decoded from the support latents may differ in orientation despite their shared starting state.
For each support mask, we select the discrete rotation that preserves the voxel grid and maximizes occupancy overlap with $M_a$.

Requiring agreement for both additions and removals reduces the risk of deleting structure obscured in one view or adding spurious geometry predicted by a single view.
At each voxel, we change the anchor occupancy only when at least $k$ aligned support masks predict the opposite state.
For the reported experiments, we set $k=2$ for both voxel additions and removals.
The occupied voxels in the refined mask define the sparse coordinates for SLAT generation.

\begin{figure*}[!t]
	\centering
	\includegraphics[width=0.92\linewidth]{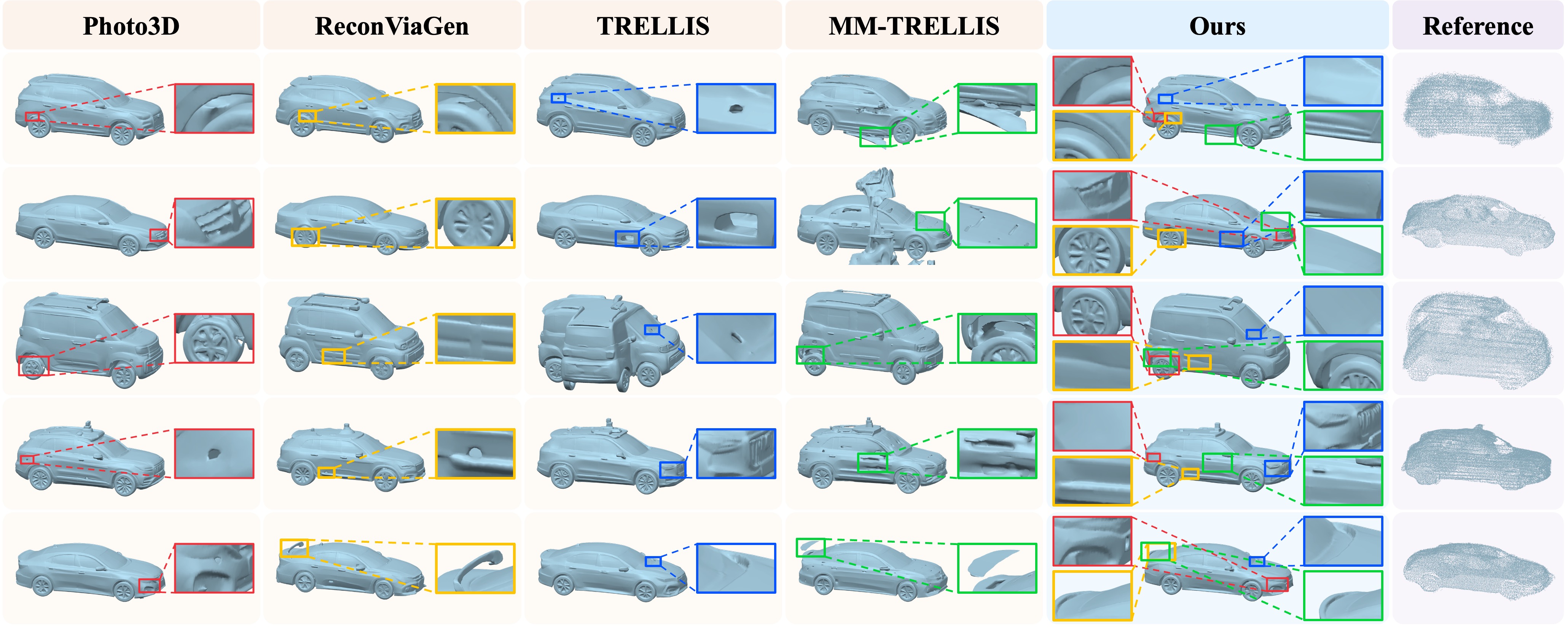}
	\caption{\textbf{Qualitative comparison of vehicle geometry on the Roadside dataset.}
All methods use the same enhanced input images.
Generated assets are rendered with uniform shading to facilitate geometric comparison.
Red boxes highlight local geometric artifacts, and the rightmost column shows the reference LiDAR point clouds.
}
 \label{render2}
\end{figure*}

\subsection{Spatially Adaptive Velocity Fusion (SVF)}
\label{sec:slat-fusion}

To suppress local prediction conflicts while preserving complementary geometry and appearance cues, we introduce Spatially Adaptive Velocity Fusion (SVF).
Since the reliability of a view varies across spatial regions, we adaptively determine its contribution within each local block based on the agreement among view-conditioned flow velocity predictions.

All view-conditioned predictions are computed from the same SLAT state on the refined structure.
At each sampling step, we partition the sparse coordinates into local cubic blocks and fuse predictions independently within each block.
For a given block, let $p_i$ denote the flow velocity prediction conditioned on image $I_i$.
We initialize the fused velocity estimate $f$ as the mean of the predictions across all input views within each block.
At each reweighting iteration, we compute the residual for each input view $i$ as
\begin{equation}
r_i=\operatorname{RMS}\!\left[d\odot(p_i-f)\right].
\label{eq:block_residual}
\end{equation}
Here, $\odot$ denotes element-wise multiplication, $d$ is the fixed per-channel scaling vector, and RMS is the root mean square over all active coordinates and channels in the block.
We map $r_i$ to a clipped Huber weight with threshold $\delta>0$
\begin{equation}
w_i=\max\!\left(w_{\min},\frac{\delta}{\max(\delta,r_i)}\right).
\label{eq:robust_weight}
\end{equation}
We apply the lower bound $w_{\min}=0.1$ before normalization to limit the suppression of cues unique to a single view.

With these weights fixed for the current iteration, we update the block prediction by weighted least squares over all input views,
\begin{equation}
\hat f=\operatorname*{arg\,min}_{g}\sum_i w_i\lVert g-p_i\rVert^2,
\label{eq:robust_slat_fusion}
\end{equation}
where $g$ is a candidate block prediction and the norm covers its active coordinates and channels.
The solution $\hat f$ is the normalized weighted average of the view-conditioned predictions and replaces $f$ in the next iteration.
We perform a fixed number of reweighting iterations at each sampling step.
Blockwise weighting allows a view to contribute strongly in regions where its predictions agree with others and reduces its influence where they conflict.
We pass the fused velocity to the original classifier-free guidance and sampling procedure.
The pretrained decoder converts the final SLAT into a 3D asset.

\section{EXPERIMENTS}

\subsection{Experimental Setting}

\begin{figure}[!t]
\centering
\includegraphics[width=0.95\linewidth]{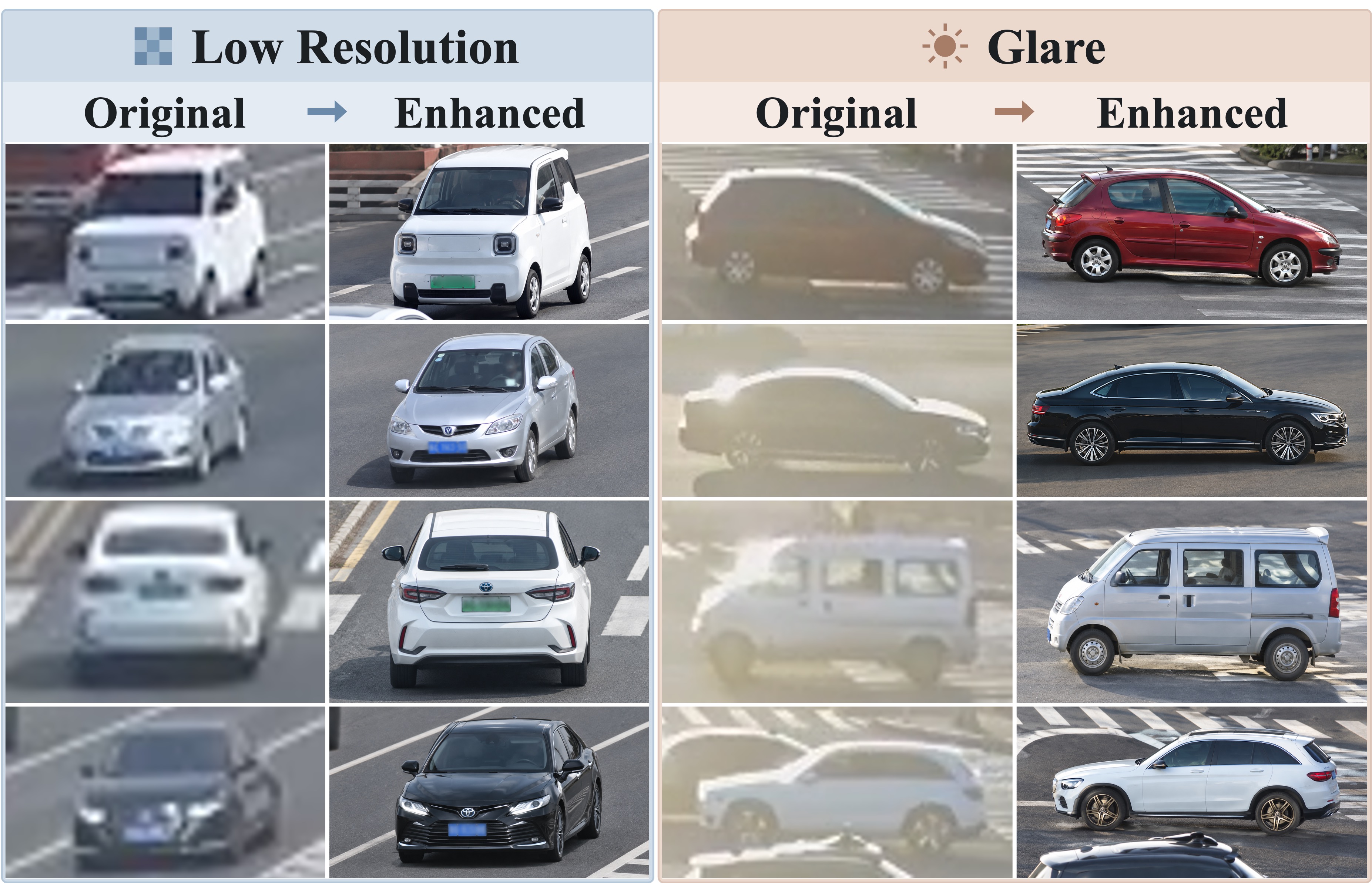}
\caption{\textbf{Generative enhancement of roadside vehicle images.}
Examples illustrate low-resolution observations (left) and images affected by glare (right).
Each vehicle crop is enhanced using the remaining views of the same vehicle as references to promote cross-view consistency.}
\label{fig:roadside_enhancement}
\end{figure}

\noindent\textbf{Datasets and Processing.}
We constructed the Roadside dataset~\cite{zhang2026beyond} from images captured by fixed roadside cameras at an urban intersection.
We segmented and cropped more than 500 vehicles across multiple views, retaining a foreground mask for each crop.
Across the dataset, the median width and height of the vehicle bounding boxes measured from the original masks were 97 and 47 pixels, respectively.
In 61.1\% of views, the vehicle bounding box was less than 60 pixels tall.
Shadows, specular reflections, and glare further obscured contours and details in the original crops.
We enhanced each crop in turn using Image 2.5, with the remaining views of the same vehicle serving as references to encourage cross-view consistency.
Fig.~\ref{fig:roadside_enhancement} shows the resulting improvement in visibility.
Despite cross-view conditioning, generative enhancement may still introduce inconsistencies in the geometry of individual vehicle parts.
We randomly selected 100 vehicles for evaluation, using the same enhanced RGB images across all methods.

For Toys4K~\cite{Stojanov2021UsingST} and Google Scanned Objects (GSO)~\cite{Downs2022GoogleSO}, we selected 100 objects per dataset for evaluation.
Each object was rendered from 24 viewpoints.
We used every sixth rendering for conditioning, starting with the first.
The remaining 20 views served as evaluation references.

\noindent\textbf{Implementation Details.}
We use TRELLIS~\cite{Xiang2024Structured3L} as the pretrained backbone of AnchorGen and its original multi-image inference as the baseline.
Both generation stages use 25 sampling steps with seed 1.
For structure re-diffusion, we use a time-rescaling factor of 3.0 and resume sampling for the support views at $t_r\approx0.765$.
We align the support masks to the anchor mask by maximizing occupancy IoU.
For local fusion, we use spatial blocks of side length 8, a Huber threshold of 0.2, and three reweighting iterations per sampling step.
Channel differences are scaled by pretrained SLAT channel standard deviations normalized to unit root-mean-square magnitude.
Experiments were run on one NVIDIA A100 80GB GPU.
We further compare our method with Photo3D~\cite{Liang2025Photo3DAP}, ReconViaGen~\cite{Chang2025ReconViaGenTA}, and MM-TRELLIS~\cite{Xiao2026MMTRELLISPG} across all three datasets.
For MM-TRELLIS, we use point clouds estimated from the input images by VGGT~\cite{Wang2025VGGTVG} for geometric guidance.

\noindent\textbf{Metrics.}
For each vehicle in the Roadside dataset, we fused LiDAR returns from multiple viewpoints in a common metric frame and used the resulting point cloud solely for geometric evaluation.
We rescaled each normalized asset uniformly to match the reference's robust extent along the principal axis, then refined its rotation and translation.
We sampled the aligned surface by back-projecting depth maps rendered from six axis-aligned views.
We measured Chamfer Distance (CD) in metres as the sum of the two directional mean nearest-neighbor distances between the sampled surface and reference point cloud, using unsquared distances.
We report precision (Prec.) and recall (Rec.) at 10\,cm and F-scores at 2, 5, and 10\,cm, all expressed as percentages.
Precision and recall measure the respective fractions of generated and reference samples with a match within the specified tolerance.

For Toys4K and GSO, we assessed rendering quality at the 20 viewpoints outside the conditioning set.
We rendered the generated 3D Gaussian assets~\cite{Kerbl20233DGS} at $256\times256$ resolution using the camera poses of those views.
For each dataset, we averaged the per-object scores for CLIP similarity, FD-DINOv2, KD-DINOv2, FD-Inception, and KD-Inception.
We compute CLIP similarity as the bidirectional mean nearest-neighbor similarity between the rendered and reference image sets, with higher values indicating better agreement.
FD and KD measure Fr\'{e}chet and kernel distances in the corresponding feature spaces using per-object estimates with dimensionality reduction.

\subsection{Roadside Vehicle Asset Generation}

\begin{table}[t]
\centering
\caption{Geometric accuracy of generated vehicle assets on the Roadside dataset.
Best results are highlighted in bold.}
\label{tab:roadside_comparison}
\begingroup
\footnotesize
\setlength{\tabcolsep}{1pt}
\renewcommand{\arraystretch}{1.18}
\begin{tabular*}{\linewidth}{@{\extracolsep{\fill}}l*{6}{c}@{}}
\toprule
Method
& \shortstack{CD $\downarrow$\\(m)}
& \shortstack{Prec. $\uparrow$\\@10\,cm}
& \shortstack{Rec. $\uparrow$\\@10\,cm}
& \shortstack{F-score $\uparrow$\\@10\,cm}
& \shortstack{F-score $\uparrow$\\@5\,cm}
& \shortstack{F-score $\uparrow$\\@2\,cm} \\
\midrule
TRELLIS~\cite{Xiang2024Structured3L} & 0.1649 & 67.96 & 92.27 & 78.04 & 59.92 & 27.40 \\
Photo3D~\cite{Liang2025Photo3DAP} & 0.1550 & 68.63 & 94.17 & 79.23 & 60.92 & 27.96 \\
ReconViaGen~\cite{Chang2025ReconViaGenTA} & 0.1736 & 67.89 & 88.35 & 76.58 & 59.61 & 27.52 \\
MM-TRELLIS~\cite{Xiao2026MMTRELLISPG} & 0.2099 & 62.05 & 86.67 & 71.65 & 54.12 & 24.52 \\
\midrule
Ours & \textbf{0.1442} & \textbf{73.39} & \textbf{95.15} & \textbf{82.72} & \textbf{64.38} & \textbf{29.12} \\
\bottomrule
\end{tabular*}
\endgroup
\end{table}

\noindent\textbf{Quantitative Comparison.}
Our method achieved the lowest Chamfer distance and the highest precision, recall, and F-scores on the Roadside dataset (Tab.~\ref{tab:roadside_comparison}).
At 10\,cm, the gain over Photo3D, the strongest competing method, was larger in precision than in recall.
The higher precision is consistent with the suppression of spurious geometry through cross-view consensus.
The concurrent increase in recall indicates that this improvement was achieved without sacrificing coverage of the measured vehicle surface.

\noindent\textbf{Qualitative Comparison.}
The generated SUVs in Fig.~\ref{render2} have similar silhouettes, but the continuity of the body panels varies across methods.
Several methods produced gaps around the rear wheel arch or a hole in the side panel, whereas our method preserved continuous surfaces in both regions.
Near the rear roofline, competing methods produced a curved protrusion or a detached surface fragment.
Our result preserves the smooth transition from the roof to the trunk.
Beyond local surface defects, competing methods also exhibited global structural inconsistencies, including spurious geometry extending through the cabin and overlapping vehicle bodies.
AnchorGen produced a single connected body in each case, retaining the low roofline of the sedan and the taller cabin profile of the van.

\subsection{Cross-Category Generalization}

\begin{table*}[t]
\centering
\caption{Quantitative comparison of novel-view rendering quality on Toys4K and GSO.
Best results are highlighted in bold.}
\label{tab:public_comparison}
\begingroup
\small
\setlength{\tabcolsep}{3pt}
\renewcommand{\arraystretch}{1.1}
\begin{tabular*}{0.95\textwidth}{@{\extracolsep{\fill}}l*{10}{c}@{}}
\toprule
& \multicolumn{5}{c}{Toys4K~\cite{Stojanov2021UsingST}} & \multicolumn{5}{c}{GSO~\cite{Downs2022GoogleSO}} \\
\cmidrule(lr){2-6}\cmidrule(lr){7-11}
\textbf{Method}
& \textbf{CLIP} $\uparrow$
& $\textbf{FD}_{\textbf{dinov2}}\!\downarrow$
& $\textbf{KD}_{\textbf{dinov2}}\!\downarrow$
& $\textbf{FD}_{\textbf{incep}}\!\downarrow$
& $\textbf{KD}_{\textbf{incep}}\!\downarrow$
& \textbf{CLIP} $\uparrow$
& $\textbf{FD}_{\textbf{dinov2}}\!\downarrow$
& $\textbf{KD}_{\textbf{dinov2}}\!\downarrow$
& $\textbf{FD}_{\textbf{incep}}\!\downarrow$
& $\textbf{KD}_{\textbf{incep}}\!\downarrow$ \\
\midrule
TRELLIS~\cite{Xiang2024Structured3L} & 89.87 & 57.63 & 0.005795 & 154.89 & 202.41 & 81.98 & 47.23 & 0.004464 & 150.05 & 135.79 \\
Photo3D~\cite{Liang2025Photo3DAP} & 86.54 & 86.94 & 0.010538 & 183.22 & 278.15 & 81.05 & 66.31 & 0.007167 & 183.79 & 219.91 \\
ReconViaGen~\cite{Chang2025ReconViaGenTA} & 91.08 & 51.77 & 0.004840 & 154.17 & 181.41 & 83.91 & 49.00 & 0.004690 & 147.53 & 122.16 \\
MM-TRELLIS~\cite{Xiao2026MMTRELLISPG} & 90.53 & 48.72 & 0.004469 & 143.15 & 156.41 & 82.83 & 43.44 & 0.003748 & 145.33 & 120.34 \\
\midrule
Ours & \textbf{91.84} & \textbf{46.98} & \textbf{0.004326} & \textbf{136.93} & \textbf{150.03} & \textbf{84.94} & \textbf{40.83} & \textbf{0.003512} & \textbf{139.48} & \textbf{108.75} \\
\bottomrule
\end{tabular*}
\endgroup
\end{table*}

\begin{figure*}[t]
	\centering
	\includegraphics[width=0.98\linewidth]{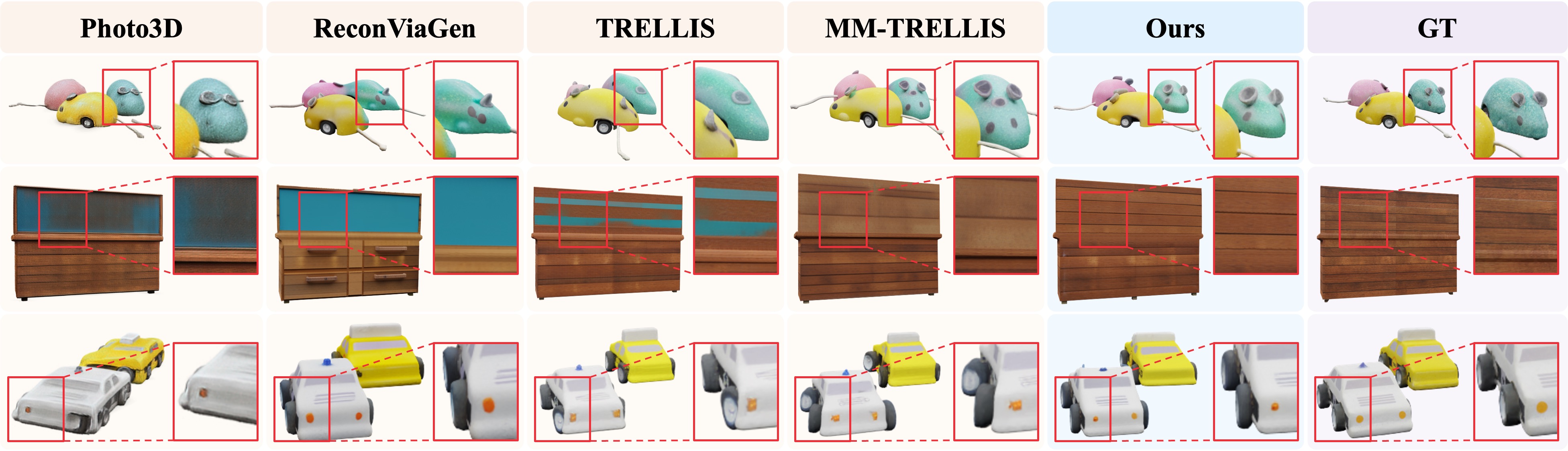}
	\caption{\textbf{Qualitative comparison of novel-view renderings on Toys4K and GSO.}
Each row presents the same object generated by different methods, with the ground-truth rendering in the rightmost column.
Enlarged regions highlight differences in local geometry, texture fidelity, and structural completeness.
}
 \label{fig:public_comparison}
\end{figure*}

\noindent\textbf{Quantitative Comparison.}
To assess generalization beyond vehicles, we applied the same inference procedure to toy models and scanned objects.
AnchorGen achieved the highest CLIP similarity and the lowest feature distances for novel-view renderings on both Toys4K and GSO (Tab.~\ref{tab:public_comparison}).
For CLIP similarity and both DINOv2 distances, the margin over the next-best method was larger on GSO than on Toys4K.
The improvements across both DINOv2 and Inception feature spaces indicate that the gains in rendering quality extend across different visual representations.
Cross-view agreement guides both structural refinement and local prediction fusion, allowing the same inference procedure to generalize across object categories without category-specific geometric constraints.

\noindent\textbf{Qualitative Comparison.}
For the bag in Fig.~\ref{fig:public_comparison}, our method preserved both the curved outline and the raised rim of the flap.
As in the ground-truth rendering, the camouflage pattern extended to the edge of the flap, whereas Photo3D produced a nearly uniform gray surface in this region.
Our rendering also preserved the rounded body and protruding ears of the turquoise toy mouse, although its surface appeared smoother than in the reference.
For the toy vehicle, our method maintained distinct wheel contours and clear separation between the wheels and the vehicle body.

\subsection{Ablation Studies}

\begin{table}[t]
\centering
\caption{Component ablation study on GSO.
Best results are highlighted in bold.}
\label{tab:gso_ablation}
\begingroup
\footnotesize
\setlength{\tabcolsep}{1.5pt}
\renewcommand{\arraystretch}{1.15}
\begin{tabular*}{\linewidth}{@{\extracolsep{\fill}}*{7}{c}@{}}
\toprule
ASC & SVF & CLIP $\uparrow$
& $\mathrm{FD}_{\mathrm{dinov2}}\!\downarrow$
& $\mathrm{KD}_{\mathrm{dinov2}}\!\downarrow$
& $\mathrm{FD}_{\mathrm{incep}}\!\downarrow$
& $\mathrm{KD}_{\mathrm{incep}}\!\downarrow$ \\
\midrule
             &              & 81.98 & 47.23 & 0.004464 & 150.05 & 135.79 \\
             & $\checkmark$ & 83.81 & 42.96 & 0.003859 & 141.10 & 114.79 \\
$\checkmark$ &              & 84.86 & 40.86 & 0.003572 & 141.14 & 113.47 \\
\midrule
$\checkmark$ & $\checkmark$ & \textbf{84.94} & \textbf{40.83} & \textbf{0.003512} & \textbf{139.48} & \textbf{108.75} \\
\bottomrule
\end{tabular*}
\endgroup
\end{table}

\begin{table}[t]
\centering
\caption{Comparison of anchor selection strategies on GSO.
Our method selects the view with the highest mean occupancy IoU.
Best results are highlighted in bold.}
\label{tab:anchor_selection}
\begingroup
\footnotesize
\setlength{\tabcolsep}{1pt}
\renewcommand{\arraystretch}{1.15}
\begin{tabular*}{\linewidth}{@{\extracolsep{\fill}}l*{5}{c}@{}}
\toprule
Selection & CLIP $\uparrow$
& $\mathrm{FD}_{\mathrm{dinov2}}\!\downarrow$
& $\mathrm{KD}_{\mathrm{dinov2}}\!\downarrow$
& $\mathrm{FD}_{\mathrm{incep}}\!\downarrow$
& $\mathrm{KD}_{\mathrm{incep}}\!\downarrow$ \\
\midrule
Base & 81.98 & 47.23 & 0.004464 & 150.05 & 135.79 \\
Random & 82.99 & 46.48 & 0.004218 & 152.79 & 140.03 \\
Lowest IoU & 81.86 & 53.94 & 0.005207 & 169.64 & 180.59 \\
Ours & \textbf{84.94} & \textbf{40.83} & \textbf{0.003512} & \textbf{139.48} & \textbf{108.75} \\
\bottomrule
\end{tabular*}
\endgroup
\end{table}

\noindent\textbf{Component Ablation.}
To isolate the contribution of each component to novel-view rendering quality, we removed ASC and SVF individually and jointly.
We evaluated all configurations in Tab.~\ref{tab:gso_ablation} on the same GSO objects and held-out views, keeping the input views and sampling settings fixed.
Adding either component alone improved all five metrics, with further gains when the two were combined.
Removing ASC from the full model caused a larger drop in CLIP similarity and larger increases in both DINOv2 distances than removing SVF.
The coarse structure determines where local features can be generated.
Regions omitted at this stage are therefore difficult to recover through subsequent feature fusion.
The two single-component variants yielded similar Inception distances, and combining the components reduced both distances further.
Even with a shared structure, individual views can provide conflicting local predictions.
Adaptive weighting reduces the influence of these discrepancies while retaining complementary geometric and appearance cues.

\begin{figure*}[t]
\centering
\includegraphics[width=0.98\linewidth]{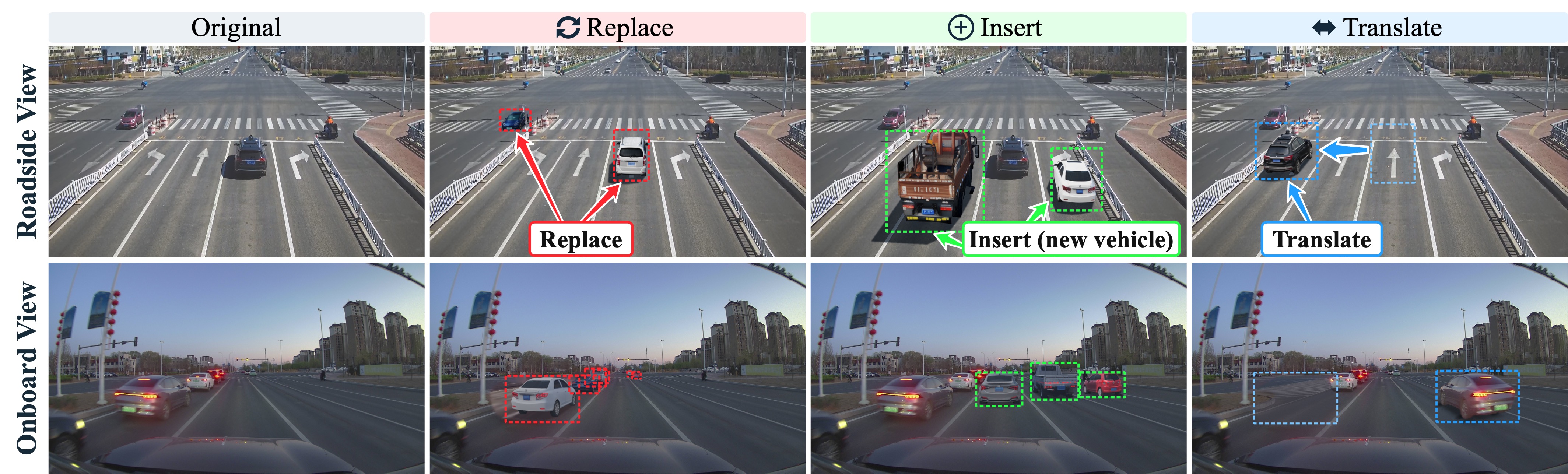}
\caption{\textbf{Traffic scene editing with vehicle assets generated by AnchorGen.}
The upper and lower rows show roadside and onboard views, respectively.
From left to right, the columns illustrate the original scene, vehicle replacement, insertion, and translation.
Colored dashed boxes indicate the regions affected by each editing operation.}
\label{fig:scene_editing}
\end{figure*}

\noindent\textbf{Anchor Selection.}
Novel-view rendering quality on GSO remained sensitive to the choice of anchor even after occupancy refinement (Tab.~\ref{tab:anchor_selection}).
We compared three selection rules while keeping the input views and all other inference settings fixed for each object.
Selecting the view with the highest mean occupancy IoU yielded the best results across all five metrics.
Uniform random selection (seed~1) yielded higher CLIP similarity and lower DINOv2 distances than the baseline, but both Inception distances increased.
Choosing the view with the lowest mean IoU worsened every metric relative to random selection.
Since all support branches start from a shared intermediate state, errors in the anchor shape may propagate across branches and persist after consensus voting.

\subsection{Application}

We demonstrate how standalone 3D vehicle assets generated from real roadside images can be reused to edit traffic scenes for autonomous driving simulation.
Fig.~\ref{fig:scene_editing} shows examples of vehicle replacement, insertion, and translation from roadside and onboard viewpoints.
Replacing vehicles changes the mix of vehicle types, body shapes, and appearances while preserving the surrounding road environment.
Inserting vehicles increases traffic density and can alter occlusion patterns, while translating vehicles changes lane occupancy and spacing.
Together, these operations allow us to vary traffic configurations while preserving the intersection layout.
Renderings of the edited scenes can supplement training and evaluation data for autonomous driving perception without requiring new field recordings for each configuration.

\section{CONCLUSIONS}

We presented AnchorGen, a framework for generating standalone 3D vehicle assets from sparse RGB observations at intersections.
We refine coarse vehicle geometry through cross-view consensus and adaptively fuse local predictions of geometry and appearance.
On the Roadside dataset, our method achieved the lowest Chamfer distance and highest F-scores against LiDAR reference point clouds among the compared methods.
The same inference procedure also improved rendering quality on Toys4K and GSO, demonstrating its applicability to other object categories.
Using the generated assets, we can replace, insert, and translate vehicles in reconstructed intersections and render RGB images of the edited scenes from new viewpoints.
These findings highlight the potential of routine roadside observations for building large and diverse libraries of realistic 3D vehicle assets for autonomous driving simulation without dedicated vehicle scans.
Despite these improvements, fine geometric details may be lost when they are clearly visible from only a single viewpoint and receive limited cross-view support.
Future work will explore visibility-aware fusion to better preserve such details under sparse and uneven observations.

\printbibliography

\end{document}